\documentclass{article}
\usepackage{spconf,amsmath,graphicx}

\usepackage[T1]{fontenc}
\usepackage{graphicx,verbatim}
\newcommand{\keypoint}[1]{\noindent\textbf{#1}}
\usepackage{colortbl}
\usepackage{algorithm}
\usepackage{algpseudocode}
\usepackage[breaklinks,colorlinks]{hyperref} %

\usepackage{amsmath,amssymb}
\usepackage{amsfonts}
\usepackage{color}
\definecolor{LightGray}{rgb}{0.95,0.95,0.95}
\definecolor{LightBlue}{rgb}{0.85,0.91,0.98}
\usepackage{multirow}
\usepackage{booktabs}
\usepackage{enumitem}

\usepackage{cleveref}
\setlist{nosep, leftmargin=14pt}

\usepackage[most]{tcolorbox}
\tcbset{
  highlightbox/.style={
    enhanced,
    colback=yellow!20,
    colframe=yellow!20,
    arc=6pt,
    boxrule=0pt,
    left=6pt, right=6pt, top=4pt, bottom=4pt,
    width=\linewidth,
    sharp corners=downhill,
  }
}

\usepackage{mwe} %

\title{DRONE: \underline{D}iff{\underline{r}}active \underline{O}ptical \underline{N}eural N{\underline{e}}tworks for Ultra--Light-Weight Medical Image Segmentation}

\name{\begin{tabular}[t]{c}
Soumitri Chattopadhyay$^{\star}$\qquad Yujie Wang$^{\dagger}$\qquad Debabrata Mandal$^{\dagger}$\qquad Ba\c{s}ar Demir$^{\star}$\\
Marc Niethammer$^{\star}$\qquad Praneeth Chakravarthula$^{\dagger}$
\end{tabular}}
\address{$^{\star}$University of California, San Diego \qquad $^{\dagger}$University of North Carolina at Chapel Hill}

\begin{document}
\maketitle
\begin{abstract}
While deep convolutional neural networks have revolutionized medical image segmentation, their reliance on power-intensive processors creates a bottleneck for real-time point-of-care diagnostics.
To bypass this, we propose a hybrid opto-electronic framework that offloads high-dimensional feature extraction directly into the system's physical optics via a \textit{diffractive optical neural network} (ONN).
By leveraging the physical properties of light such as diffraction and interference, this model executes complex spatial convolutions at the speed of light with near-zero energy consumption.
We introduce several optical architectural variants, and demonstrate through physically grounded simulations that hybrid opto-electronic neural networks achieve competitive performance against state-of-the-art lightweight electronic networks alone on skin lesion segmentation tasks.
This work establishes a scalable ``digital twin'' for future medical devices that compute natively within the imaging optics, enabling high-resolution, sub-nanosecond latency inference at the edge device.
Source codes will be made public at: \href{https://github.com/ucsdbiag/DRONE}{https://github.com/ucsdbiag/DRONE}.
\end{abstract}
\begin{keywords}
Optical neural networks, Medical image segmentation, Digital twin simulation, Real-time inference, Passive computation.
\end{keywords}

\vspace{-3mm}
\section{Introduction}
\vspace{-2mm}

Deep convolutional neural networks (CNNs) \cite{resnet}, particularly U-Net~\cite{ronneberger2015unet} and its variants \cite{chen2021transunet,utnetv2}, have revolutionized medical image segmentation across modalities. However, their deployment for high-resolution, real-time intraoperative guidance is constrained by the energy and thermal demands of silicon GPUs/TPUs. Even lightweight architectures \cite{i2unet,dsunet,utnetv2} remain limited by GPU latency and power constraints, hindering integration into point-of-care diagnostic devices.

Diffractive optical neural networks (ONNs) \cite{lin2018all,mengu2020analysis,li2019class,rahman2021ensemble,kulce2021all,luo2023quantitative}, which utilize light itself as the primary compute engine, offers a transformative paradigm for overcoming the electronic bottleneck.
By exploiting physical phenomena such as diffraction and interference to execute complex convolutions \cite{goodman2017fourier}, ONNs can perform high-dimensional feature extraction at the speed of light.
Because these optical layers are passive, they offload compute-intensive operations to an energy-efficient optical front-end, followed by an ultra-lightweight electronic back-end, enabling sub-nanosecond latency, high energy efficiency, and massive parallelism.

Here, we introduce a \textbf{\textit{hybrid opto-electronic neural network}} for \underline{dense visual prediction}, particularly focused on \textit{medical image segmentation} through \textbf{\textit{diffractive optical computing}}. Our framework comprises three architectures of increasing sophistication, each grounded in physically realizable optical principles: \textit{\textbf{(i)}} a \textbf{baseline cascade of diffractive layers} coupled with a \textit{lightweight digital decoder};\textit{ \textbf{(ii)}} a \textbf{visual attention-like variant} employing \underline{learnable transmittance masks} that implement soft spatial weighting atop the diffractive layers; and \textit{\textbf{(iii)}} a \textbf{diffractive U-Net} featuring \underline{skip connections realized via beam splitters}, bridging the optical encoder to the digital decoder. While physical fabrication will be pursued in future work, our simulations rigorously model wave propagation physics and \textit{serve as a validated digital twin for the physical system}. Evaluated on skin lesion segmentation benchmarks \cite{isic2017,isic2018,ham10k}, our architectures achieve performance on par with state-of-the-art lightweight segmentation networks \cite{ruan2022malunet,rahman2025aulunet}, demonstrating that optical front-ends can effectively replace conventional convolutional feature extractors.

Our contributions are three-fold: \textbf{(1)~We propose the first diffractive optical neural network for dense visual segmentation}, establishing a new paradigm for medical image analysis that leverages wave-based computation. \textbf{(2)~We introduce three physically grounded architectures} -- baseline, attention-enhanced, and U-Net variants -- each designed with optical realizability as a core constraint, ensuring direct translatability to hardware. \textbf{(3)~We show that hybrid opto-electronic networks achieve competitive performance against purely electronic lightweight models} on a clinically relevant segmentation task, validating the viability of optical computing for energy-efficient edge medical imaging.

\vspace{-3mm}
\section{Hybrid Opto-Electronic Segmentation}\label{sec:methodology}
\vspace{-2mm}

This sections details the physical modeling of diffractive neural network, our baseline architecture and enhancements, and their physical interpretation.
All variants are trained end-to-end through differentiable wave-optics simulation.

\begin{figure}[t!]
    \centering
    \includegraphics[width=0.98\linewidth]{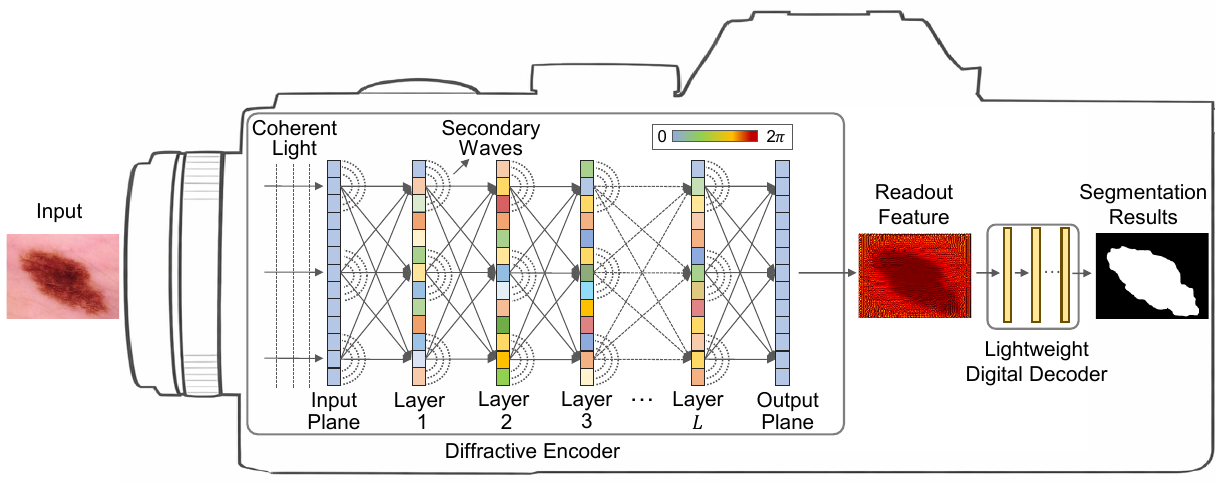}
    \caption{Schematic of an imaging device with a hybrid opto-electronic neural network. The physical optics of the device act as an encoder passively computing image features, which are fed into a lightweight digital decoder to produce the segmentation results.}
    \label{fig:teaser}
\end{figure}

\subsection{Preliminaries: Diffractive Layer}
\label{sec:preliminaries}

\keypoint{Layered diffractive architecture.}
A diffractive neural network consists of $L$ cascaded diffractive layers~\cite{lin2018all}. 
Let $U^{(\ell)}(x,y) \in \mathbb{C}$ denote the complex optical field after the $\ell$-th layer, with $U^{(0)}$ being the input light field. 
Each layer performs free-space propagation followed by spatially-varying phase modulation.

\keypoint{\textit{Free-space propagation.}}
Propagation from layer $(\ell-1)$ to layer $\ell$ over distance $z^{(\ell)}$ is modeled using the Angular Spectrum Method (ASM)~\cite{goodman2005introduction}:
\vspace{-3mm}
\begin{equation}
\resizebox{\linewidth}{!}{
$\tilde{U}^{(\ell)}
= \mathcal{P}_{\mathrm{asm}}(U^{(\ell-1)}, z^{(\ell)}) = 
\mathcal{F}^{-1}
\Big\{
\mathcal{F}\{U^{(\ell-1)}\}
\cdot
H(f_x,f_y;\,z^{(\ell)})
\Big\}$.}
\label{eq:asm}
\end{equation}
$\mathcal{F}$ is the 2D Fourier transform and $H(f_x,f_y;z)$ is the free-space transfer function:
\vspace{-3mm}
\begin{equation}
\resizebox{\linewidth}{!}{
$H(f_x,f_y;z)
=
\exp\!\left(
j\,\frac{2\pi z}{\lambda}
\sqrt{1-\lambda^2(f_x^2+f_y^2)}
\right)
\,\mathbf{1}{\{f_x^2+f_y^2\le\lambda^{-2}\}}$,}
\label{eq:transfer}
\end{equation}
where $\lambda$ denotes the wavelength and $(f_x,f_y)$ are spatial frequency coordinates. $\mathbf{1}\{\cdot\}$ is an indicator function; equals $1$ if the condition holds and $0$ otherwise. \Cref{eq:asm} accounts for wave diffraction and interference across the field.

\keypoint{\textit{Phase modulation.}}
The propagated field is then modulated by a thin diffractive optical element (DOE) with spatially-varying phase delay:
\vspace{-3mm}
\begin{equation}
U^{(\ell)}(x,y)
=
\tilde U^{(\ell)}(x,y)
\, e^{j\phi^{(\ell)}(x,y)},
\label{eq:phase_modulation}
\end{equation}
where $\phi^{(\ell)}(x,y)\in\mathbb{R}$ is a learnable phase mask.
This modulation preserves amplitude while altering phase. 
Stacking multiple layers yields alternating diffraction-induced interference and phase modulation.

\keypoint{\underline{Connection to convolutional layers.}}
To clarify the structural relation to convolutional architectures, we first consider a linear convolutional layer:
$
\mathbf{f}^{(\ell)}
=
\mathbf{K}^{(\ell)} * \mathbf{f}^{(\ell-1)}
+
\mathbf{b}^{(\ell)},
\label{eq:cnn_linear}
$
where $*$ denotes convolution, $\mathbf{K}^{(\ell)}$ is a learned convolution kernel, and $\mathbf{b}^{(\ell)}$ is a bias term applied pointwise.

Under the scalar and paraxial approximation, propagation in \Cref{eq:asm} is equivalent to convolution with a diffraction kernel $h_{z^{(\ell)}}$. 
The $\ell$-th diffractive layer can thus be written as $U^{(\ell)}(x,y) =\big(U^{(\ell-1)} * h_{z^{(\ell)}}\big)(x,y)
\, e^{j\phi^{(\ell)}(x,y)}.$
The convolution term induces global spatial mixing across the field, while the phase factor performs spatially-local modulation.

From an operator perspective, both layers consist of spatial mixing (convolution) followed by a spatially local transformation. 
The key difference lies in parameterization: CNN kernels are freely learned, whereas the diffraction kernel is physically determined by propagation and only the phase mask is learnable. 
Unlike CNNs, which introduce nonlinear activations at each layer, diffractive layers remain linear, with nonlinearity arising only at final intensity readout.

\subsection{Baseline: Diffractive Sequential Network}
\label{sec:optical_encoder}
Given an RGB image $\mathbf{X}\in\mathbb{R}^{3\times H\times W}$, 
we apply a $1\times1$ convolution to project it to a single-channel amplitude map, which defines the input complex field $U^{(0)}$ under zero initial phase.

\keypoint{Multi-layer diffractive propagation in the encoder:}
The baseline diffractive encoder consists of multiple diffractive layers stacked sequentially, referred to as the Diffractive Sequential Network (DSN).
Accordingly, the input field $U^{(0)}$ then propagates through $L$ cascaded diffractive layers, giving the output field: 

\vspace{-6mm}
\begin{equation*}
\resizebox{\linewidth}{!}{$
\displaystyle
U^{(L)}
=
\Big(
\mathcal{P}_{\mathrm{asm}}\!\Big(
\cdots
\Big(
\mathcal{P}_{\mathrm{asm}}\!\big(
U^{(0)},\, z^{(1)}
\big)
\odot e^{j\phi^{(1)}}
\Big)
\cdots,\, z^{(L)}
\Big)
\Big)
\odot e^{j\phi^{(L)}}.
$}
\end{equation*}
where $\odot$ denotes element-wise multiplication.

\keypoint{Feature Readout:}
We get two forms of optical feature representations at the output plane of the diffractive encoder:

\keypoint{\textit{(i) Intensity-based readout.}}
Detectors in standard optical systems measure intensity: 
\vspace{-2mm}
\begin{equation} \label{eq:intensity}
I^{\text{intensity}} = |U^{(L)}|^2 = \operatorname{Re}(U^{(L)})^2
          + \operatorname{Im}(U^{(L)})^2,
\end{equation}
which corresponds to incoherent optical detection and is directly implementable using conventional image sensors in practical deployment.

\keypoint{\textit{(ii) Phase-aware readout.}}
In addition, we consider a phase-aware complex-field representation that preserves both real and imaginary parts of the complex field:
\vspace{-2mm}
\begin{equation}
I^{\text{phase}} =
\big[
\operatorname{Re}(U^{(L)}),\;
\operatorname{Im}(U^{(L)})
\big].
\end{equation}
Direct measurement of complex fields requires interferometric techniques and is more experimentally involved, but this representation is accessible in simulation.

\keypoint{Lightweight Segmentation Decoder:}
The optical features $I_L$ (single-channel $I_L^{\text{intensity}}$ or two-channel $I_L^{\text{phase}}$) are fed to a lightweight digital decoder backend $\mathcal{D}_\theta$ comprising
three convolutional blocks followed by $1\times1$ projection layer:
\vspace{-2mm}
\begin{equation*}
\resizebox{\linewidth}{!}{$
\displaystyle
h_0 = \mathcal{B}_0(I_L), \quad
h_1 = \mathcal{B}_1(h_0), \quad
h_2 = \mathcal{B}_2(h_1), \quad
\hat{Y} = \textsc{Conv}_{1\times1}(h_2).
$}
\end{equation*}
Each block is defined as
$
\mathcal{B}_j(\cdot) =
\textsc{ReLU}\!\left(
\textsc{GN}\!\left(
\textsc{Conv}_{3\times3}(\cdot)
\right)
\right),
$
and \textsc{GN} denotes Group Normalization.
The channel progression of $\mathcal{D}_\theta$ is given by

\vspace{-6mm}
\begin{equation*}
\resizebox{\linewidth}{!}{$
\displaystyle
\mathbb{R}^{C_{\text{in}}\times H\times W}
\xrightarrow{\mathcal{B}_0}
\mathbb{R}^{32\times H\times W}
\xrightarrow{\mathcal{B}_1}
\mathbb{R}^{32\times H\times W}
\xrightarrow{\mathcal{B}_2}
\mathbb{R}^{32\times H\times W}
\xrightarrow{\textsc{Conv}_{1\times1}}
\mathbb{R}^{1\times H\times W},
$}
\end{equation*}
where $C_{\text{in}}\in\{1,2\}$ based on the optical readout.
All convolutions use $3\times3$ kernels with unit stride and appropriate padding, preserving spatial resolution.
The decoder contains about $40$K parameters, maintaining lightweight design.
The final $1\times1$ layer produces a single-channel logit map $\hat{Y}\in\mathbb{R}^{1\times H\times W}$ for segmentation.

\keypoint{Training Objective:} 
We use a weighted combination of Binary Cross-Entropy, Dice and Focal-Tversky \cite{abraham2019novel} losses to train our models for our segmentation task: 

$\mathcal{L}_{total} = \lambda_{Dice}\mathcal{L}_{Dice} + \lambda_{BCE}\mathcal{L}_{BCE} + \lambda_{Focal}\mathcal{L}_{Focal}$

\noindent The lightweight decoder and the loss objective are fixed across all of our model variants, unless stated otherwise. Hyperparameters follow standard values: $\alpha=0.7,\beta=0.3,\gamma=0.75;\text{ weights are }\lambda_{Dice}=\lambda_{BCE}=0.35, \lambda_{Focal}=0.3$.

\subsection{Optical Attention via Learnable Transmittance}
\label{sec:attn}

We extend the phase-only diffractive layer by introducing a learnable, spatially varying transmittance mask 
$t_\ell(x,y)\in[t_{\min},1]$ that modulates the amplitude:
\vspace{-3mm}
\begin{equation}
U^{(\ell)}(x,y)
=
t_\ell(x,y)\,
\tilde{U}^{(\ell)}(x,y)
\,e^{j\phi^{(\ell)}(x,y)},
\label{eq:optical_attention}
\end{equation}
where $\tilde{U}^{(\ell)}$ denotes the propagated field.
The transmittance is parameterized by a learnable gate map 
$g_\ell\in\mathbb{R}^{H\times W}$ and constrained to a physically valid range:
$
t^{(\ell)}(x,y)
=
\texttt{clamp}\!\big(g_\ell(x,y), \, t_{\min},\, 1\big),
\, t_{\min}=0.1.
\label{eq:transmittance}
$
Initializing $g_\ell$ near $1$ recovers the phase-only baseline, allowing the model to learn spatial attenuation only when beneficial. 
The upper bound enforces passive optical modulation, while the lower bound prevents signal extinction and stabilizes optimization.
We refer to this mechanism as \underline{\textbf{\emph{optical attention}}}, a static learned spatial gate that encodes task-specific amplitude weighting within the optical stack.

\subsection{Diffractive U-Nets}
\label{sec:unet}
In the sequential D$^2$NN (Sec.~2.2), only the output at the layer $L$ is provided to the decoder. 
To inject intermediate optical representations, we introduce skip connections from selected diffractive layers, analogous to U-Net~\cite{ronneberger2015unet}.

\keypoint{\textit{Skip Intensity Taps.}}
Let $\mathcal{S}\subset\{0,\ldots,L{-}2\}$ denote the selected skip indices (at most two evenly spaced layers in our implementation). 
For each $\ell\in\mathcal{S}$, we extract the intensity 
$I_\ell = |U_\ell|^2$. These intermediate intensities serve as skip features for the decoder.
Physically, each tap can be implemented using a beam splitter that diverts a small fraction of optical power to a detector, with the remaining power continuing through the stack. 
For two taps with 10\% diversion each, approximately $0.9^2=81\%$ of the power reaches the final layer.

\keypoint{\textit{Decoder Integration.}}
The decoder processes the final feature and incorporates earlier layers' skip features via channel concatenation:
\vspace{-3mm}
\begin{equation*}
\resizebox{\linewidth}{!}{$
\displaystyle
h_0 = g_0(I_L),\quad
h_k = g_k\!\big([h_{k-1}; I_{\mathcal{S}[|\mathcal{S}|-k]}]\big),\; 
k=1,\ldots,|\mathcal{S}|,\quad
\hat{Y} = \textsc{Conv}_{1\times1}(h_{|\mathcal{S}|}).
$}
\label{eq:decoder_skip}
\end{equation*}
$g_k$ are Conv--GroupNorm--ReLU blocks and $[\cdot;\cdot]$ denotes channel concatenation.
Since all diffractive layers operate at identical spatial resolution, no upsampling is required, and skip connections reduce to single-channel concatenations.
For $L=6$, we use $\mathcal{S}=\{1,3\}$. 
The decoder maps
$1 \rightarrow 32 \rightarrow 33 \rightarrow 32 \rightarrow 33 \rightarrow 32 \rightarrow 1$
channels, each 32ch.$\to$33ch. expansion is from skip intensity concatenation.

\begin{table}[t]
\centering
\setlength{\tabcolsep}{8pt}
\caption{Mapping from opto-electronic simulation modules to optical components.}
\label{tab:physical}
\resizebox{\linewidth}{!}{
\begin{tabular}{ll}
\toprule 
\textbf{Opto-electronic Module} & \textbf{Physical Counterpart} \\
\midrule
RGB encoding & Camera acquisition + SLM illumination \\
Phase mask $\phi^{(\ell)}$ & Diffractive optical element (DOE) or metasurface \\
Transmittance $t^{(\ell)}$ & Amplitude-modulating SLM or absorptive mask \\
ASM propagation & Free-space diffraction ($z = 2$ cm) \\
Intensity detection & CMOS or CCD sensor \\
Skip connections & Beam splitters \\
Electronic decoder & On-device digital processing \\
\bottomrule
\end{tabular}}
\end{table}

\vspace{2mm}
\keypoint{\underline{Physical interpretability of optical components:}}
The proposed opto-electronic pipeline maps directly onto physical optical components. \Cref{tab:physical} summarizes the correspondence between simulated modules and their physical counterparts.

\vspace{-3mm}
\section{Experiments and Results}
\vspace{-2mm}

\keypoint{Datasets:}
We evaluate on three skin lesion segmentation datasets: HAM10000 \cite{ham10k}, ISIC2017 \cite{isic2017}, and ISIC2018 \cite{isic2018}. ISIC2017 and ISIC2018 use pre-defined splits; we apply a $70/10/20\%$ split for HAM10000. \textit{This well-studied dermoscopic segmentation task demonstrates practical benefits of our lightweight opto-electronic networks.}

\keypoint{Implementation Details:}
We implemented all models in PyTorch~\cite{pytorch} and trained on an NVIDIA RTX 3090 for 100 epochs using $128\times128$ images, batch size 16, Adam~\cite{kingma2014adam}, cosine-annealing learning rate ($1e-3$), and standard augmentations. GPU memory usage ranged around \textbf{278--382 MB}, with checkpoints \textbf{under 0.8 MB}. Upon fabrication, passive diffractive components will perform optical encoding, leaving only the lightweight decoder for electronic computation.

\keypoint{Metrics:}
Following \cite{rahman2025aulunet,ruan2022malunet}, we report DSC, mIoU, GFLOPs, and parameters (M). Metrics are computed at native resolution after bilinearly upsampling from $128\times128$ predictions.

\vspace{-3mm}
\subsection{Comparison among ONN Model Variants}\label{sec:variants}

\begin{figure}[t]
    \centering
    \includegraphics[width=1\linewidth]{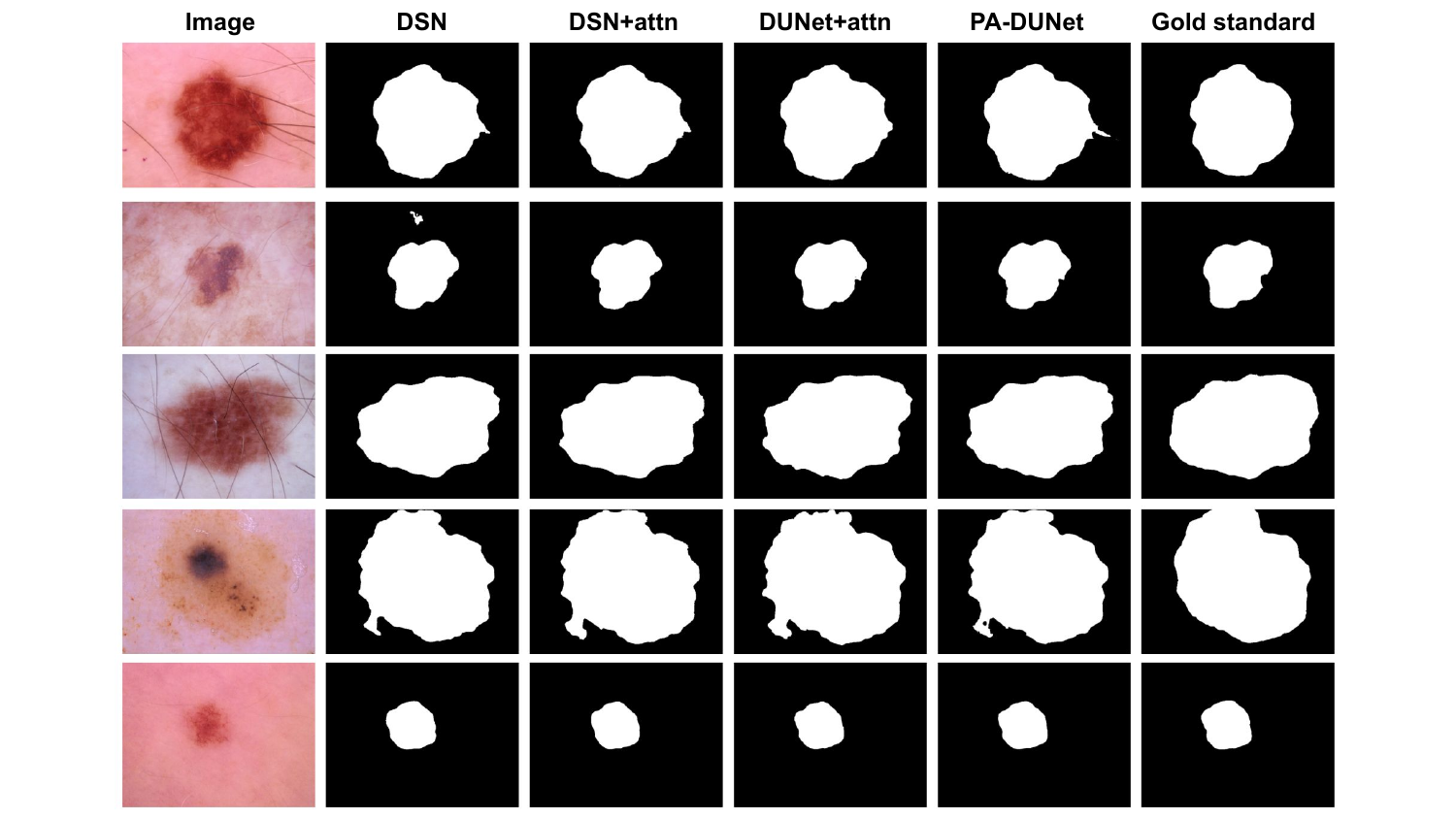}
    \vspace{-7mm}
    \caption{Qualitative visualization of segmentations predicted by different ONN variants.}
    \vspace{-3mm}
    \label{fig:qualitative}
\end{figure}

We compare segmentation performance across proposed model variants on skin lesion segmentation datasets: Diffractive Sequential Network \textbf{(DSN)}, adding optical attention \textbf{(DSN+attn.)}, Diffractive U-Net \textbf{(DUNet)}, and their phase-aware variants \textbf{(PA)}. The results are in \autoref{tab:variants}, and we also show qualitative examples of segmentations in \autoref{fig:qualitative}.

All variants remain efficient (0.119--0.218M parameters, 0.319--0.339 GFLOPs), with negligible optical encoder overhead. Phase-aware decoders consistently improve performance, particularly on ISIC2018 (PA-DSN: +1.72\% DSC), highlighting the value of complex wavefront information. Optical attention improves ISIC2017 but degrades HAM10000. Best results vary by dataset: PA-DUNet on HAM10000 (88.15\% DSC), PA-DSN on ISIC2018 (86.06\%), and DSN+attn on ISIC2017 (85.68\%). UNet variants show the most consistent cross-dataset performance.

\vspace{-5mm}
\begin{table}[h]
\centering
\caption{Comparison of our proposed diffractive network variants on skin lesion segmentation datasets.
Best performance per-dataset column is in \textbf{bold}.}
\label{tab:variants}
\setlength{\tabcolsep}{4pt}
\resizebox{\linewidth}{!}{
\begin{tabular}{lcc|cc|cc|cc}
\toprule
\multirow{2}{*}{Model Variant} & \multirow{2}{*}{\#Params (M)$\downarrow$} & \multirow{2}{*}{GFLOPs$\downarrow$} & \multicolumn{2}{c|}{\textbf{HAM10000}} & \multicolumn{2}{c|}{\textbf{ISIC2018}} & \multicolumn{2}{c}{\textbf{ISIC2017}} \\
\cmidrule(lr){4-5} \cmidrule(lr){6-7} \cmidrule(lr){8-9}
 & & & \textbf{mIoU}$\uparrow$ & \textbf{DSC}$\uparrow$ & \textbf{mIoU}$\uparrow$ & \textbf{DSC}$\uparrow$ & \textbf{mIoU}$\uparrow$ & \textbf{DSC}$\uparrow$ \\
\midrule
DSN                 & 0.119 & 0.319 & 81.07 & 87.49 & 76.72 & 84.34 & 77.49 & 85.44 \\
PA-DSN              & 0.118 & 0.320 & 81.77 & 88.05 & \textbf{78.15} & \textbf{86.06} & 78.19 & 86.00 \\
\midrule
DSN+attn            & 0.218 & 0.319 & 80.19 & 87.02 & 76.38 & 84.17 & 77.57 & 85.68 \\
PA-DSN+attn         & 0.216 & 0.320 & 81.63 & 87.92 & 76.62$^\ddagger$ & 84.48$^\ddagger$ & \textbf{79.01} & \textbf{86.58} \\
\midrule
DUNet               & 0.118 & 0.325 & 81.07 & 87.53 & 77.08 & 85.48 & 76.80 & 85.19 \\
DUNet+attn          & 0.216 & 0.325 & 81.55 & 87.78 & 77.56 & 85.73 & 77.28 & 85.44 \\
\midrule
PA-DUNet            & 0.119 & 0.339 & \textbf{81.97} & \textbf{88.15} & 76.76 & 84.54 & 77.14 & 85.32 \\
PA-DUNet+attn       & 0.217 & 0.339 & 81.91 & 88.11 & 76.70 & 84.50 & 77.08 & 85.28 \\
\bottomrule
\end{tabular}
}
\end{table}

\begin{figure}[h]
    \centering
    \includegraphics[width=\linewidth]{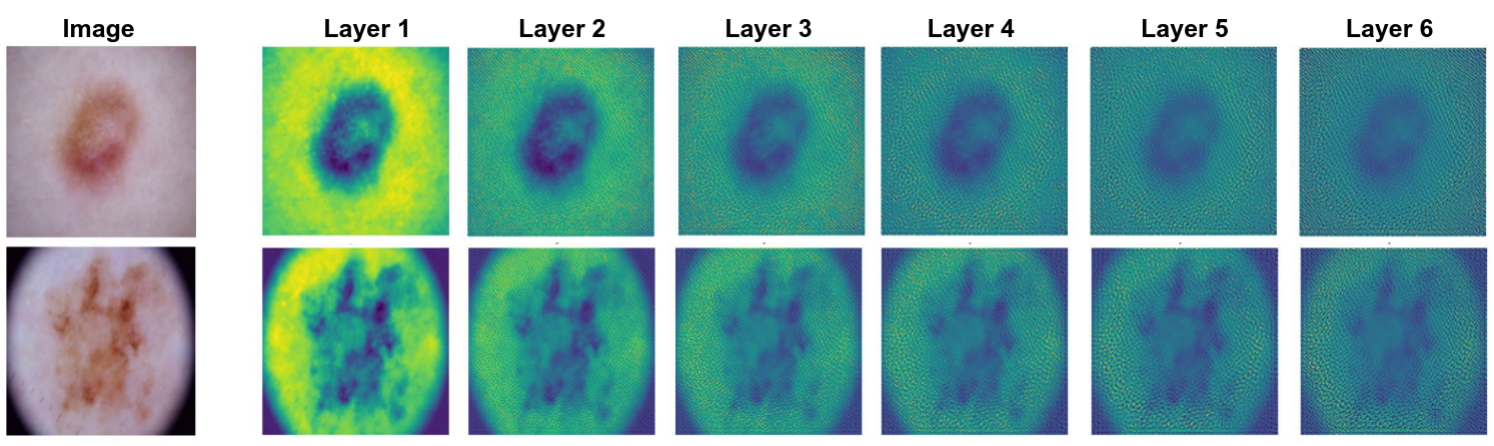}
    \vspace{-8mm}
    \caption{Visualization of diffractive encoder layer features.}
    \label{fig:opt_feat}
\end{figure}

\keypoint{\textit{What do the optical features look like?}} \autoref{fig:opt_feat} shows the optical intensity distributions across the DSN encoder's diffractive layers. While the lesion's geometry remains largely intact in early layers, successive free-space propagation and trainable phase modulation induce global spatial mixing, producing complex speckle and interference patterns. This reflects high-dimensional feature extraction and optical energy redistribution for subsequent digital decoding.

\vspace{-2mm}

\vspace{-6mm}
\subsection{Performance vs. Computational Cost Tradeoff}\label{sec:sota}

\begin{figure}[t]
    \centering
    \includegraphics[width=\linewidth]{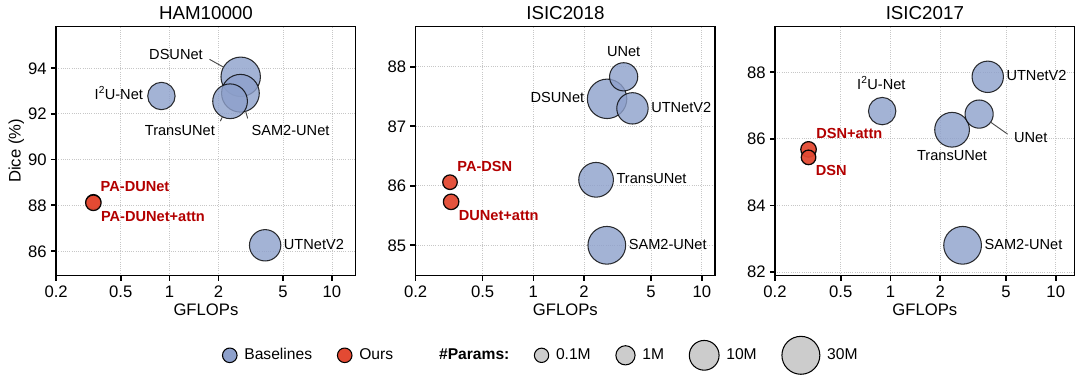}
    \vspace{-7mm}
    \caption{Comparing performance (Dice) vs. throughput (in GFLOPs) tradeoff for our two best ONN variants per dataset against prior SOTA skin lesion segmentation models.}
    \label{fig:tradeoff}
\end{figure}

We position our work against prior SoTA segmentation networks~\cite{chen2021transunet, ronneberger2015unet, utnetv2, dsunet, sam2unet, i2unet} in terms of tradeoff between performance and throughput. Depicted in \autoref{fig:tradeoff}, we see that although there exist models that perform better than our variants on all 3 datasets, we lead in computational cost by significant margins. The performance gap between ONNs and CNNs is expected, as CNNs are fully electronic and jointly optimized, whereas ONNs rely on physical light propagation through diffractive layers before electronic processing. Nonetheless, the gap to SoTA CNNs narrows to $\approx2\%$ on ISIC datasets, outperforming~\cite{sam2unet} on ISIC2017/2018 and~\cite{utnetv2} on HAM10000. Our results demonstrate reliable dense segmentation with physically realizable optical front-ends, the first such result for diffractive optical networks.

\vspace{-2mm}
\section{Discussion and Conclusion}
\vspace{-2mm}

\keypoint{Current Limitations.} While we do not fabricate hardware in this study, we establish a mathematical proof-of-concept and optimize the architecture to bridge optical physics and clinical deep learning.
We demonstrate that the simulated diffractive layers can effectively offload feature extraction from electronic backends to physical optical frontend. 
This establishes a validated design space for low-power medical devices and a scalable benchmark for performance, latency, and parameter-reduction trade-offs in optical medical image computing.

\keypoint{Future Work.} Moving from a ``digital twin'' simulation to physical hardware implementation introduces several practical real-world non-idealities. 
While our simulations assume coherent light, fabricated medical devices must contend with potential contrast loss from partial incoherence and chromatic aberrations, and real-world fabrication errors.
Practical challenges like micron-scale mechanical alignment of diffractive optical layers are absent in perfectly aligned digital simulation. 
Addressing these gaps is essential as they define the robustness required for the eventual translation of these high-speed, passive architectures into reliable clinical instruments.

\keypoint{Conclusion.}
We established the foundation for diffractive optical computing for medical imaging, and demonstrate that passive optical encoders with a light-weight electronic decoder can achieve competitive performance to state-of-the-art digital-only neural networks. 
This work highlights the growing energy consumption and hardware latency of electronic processors as neural networks become increasingly compute-intensive.
We hope that this work will inspire researchers to shift from purely silicon-based electronics to hybrid physical optical layer compute, allowing for future low-energy passive computing medical images that can natively perform sub-nanosecond latency inference on edge devices.

\section{Compliance with Ethical Standards}

This research study was conducted retrospectively using human subject data made available in open access from the datasets aptly cited in our paper. Ethical approval was not required, as confirmed by the respective licenses attached with the open access data.

\bibliographystyle{IEEEbib}
\bibliography{strings,main}

\end{document}